\documentclass[conference]{IEEEtran}
\usepackage{times}
\usepackage[numbers,sort&compress]{natbib}
\usepackage[T1]{fontenc}
\usepackage{url}
\usepackage{booktabs}
\usepackage{multirow}
\usepackage{amsmath,amssymb,mathtools}
\usepackage{xcolor}
\usepackage{graphicx}
\usepackage{microtype}
\usepackage[bookmarks=true,hidelinks]{hyperref}
\usepackage[capitalize,noabbrev]{cleveref}

\hypersetup{
  pdftitle={LoopRUA: A Self-Improving Robot-Use Agent: the Winning Solution to PhyRC 2027 Phase 1},
  pdfsubject={Robotics},
  pdfkeywords={robot-use agent; RUA; recursive self-improvement; RSI; agentic robotics; code as policies; robot-assisted dressing; deformable object manipulation; multi-robot manipulation}
}

\newcommand{\method}{LoopRUA}
\newcommand{\E}{\mathbb{E}}

\newcommand{\figfile}[2]{\IfFileExists{#1}{\includegraphics[width=#2]{#1}}{\fbox{\parbox[c][2.5cm][c]{\dimexpr#2-2\fboxsep-2\fboxrule}{\centering\footnotesize missing: \detokenize{#1}}}}}

\crefname{section}{Sec.}{Secs.}
\Crefname{section}{Section}{Sections}
\crefname{figure}{Fig.}{Figs.}
\crefname{table}{Table}{Tables}

\title{\method{}: A Self-Improving Robot-Use Agent:\\
the Winning Solution to
PhyRC 2027 Phase 1}

\author{\IEEEauthorblockN{Jiaming Wang}
\IEEEauthorblockA{Dexmate and National University of Singapore}
\and
\IEEEauthorblockN{Harold Soh}
\IEEEauthorblockA{National University of Singapore}}

\begin{document}
\maketitle

\begin{abstract}
Robot-use agents (RUAs), which operate a robot through its sensors and actuators, have demonstrated tabletop, dexterous,
and household manipulation, including folding garments on a table, yet little research has examined how they manipulate
deformable objects with two coordinated robots. We present \method{}, a robot-use agent that improves a program through
recursive self-improvement (RSI) on a long-horizon task in which two mobile manipulators dress a seated manikin in a
T-shirt. In a closed loop, a coding agent with fixed weights formulates hypotheses, tests them on the simulated robots
under human supervision, verifies each resulting modification, and revises the program, its tools, and its memory
accordingly. The
resulting system won Phase~1 of the ICRA 2027 PhyRC challenge, obtaining the full 50 points on every hidden
layout at 0.39 points per second, compared to 0.16 for the only other team with full points.
Project page: \url{https://jiaming.im/looprua/}
\end{abstract}

\begin{IEEEkeywords}
Robot-use agents, recursive self-improvement, agentic robotics, code as policies, robot-assisted dressing, deformable object manipulation, multi-robot systems.
\end{IEEEkeywords}

\section{Introduction}
\label{sec:intro}

In agentic robotics~\cite{wang2026survey}, agents based on vision-language models (VLMs) are increasingly employed to
operate robots. Such a \emph{robot-use agent} (RUA) perceives the environment through the sensors of the robot and acts
by invoking tools or generating code~\cite{isola2026robotuse,chu2026openrua,yuan2026democratizing}. However, when the
agent operates at run time, every decision depends on VLM inference~\cite{qian2026specrua}. A complementary line of
research therefore extends code as policies~\cite{liang2023code} and employs the agent at development time to generate a
frozen program that executes without a
VLM~\cite{hu2026embodied,sun2026bennufork,huang2026grimodex,cherepanov2026gigaevo}. Since the agent revises this program
from the outcomes of its own experiments while the weights of the VLM remain fixed, this process has been termed
recursive self-improvement (RSI)~\cite{hu2026embodied,huawei2026scaling,liu2026robotarsi,zhang2026ruaarena}, and a
recent survey names continual self-improvement as a central emerging frontier of agentic robotics~\cite{wang2026survey}.

\begin{figure}[t]
\centering
\figfile{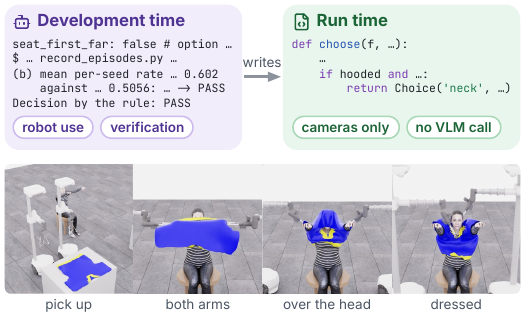}{\columnwidth}
\caption{\textbf{A robot-use agent experiments on simulated robots at development time and generates a program that
dresses the manikin autonomously.} Top left (purple): a hypothesis implemented as an option, and the decision of the
verification that admitted the configuration containing it. The option (\texttt{seat\_first\_far})
modifies the
viewpoint for measuring the collar at its first pull onto the neck. Top right
(green): the supervisor of the camera-only program. Bottom: four frames of one episode.}
\label{fig:teaser}
\end{figure}

\begin{figure*}[t]
\centering
\figfile{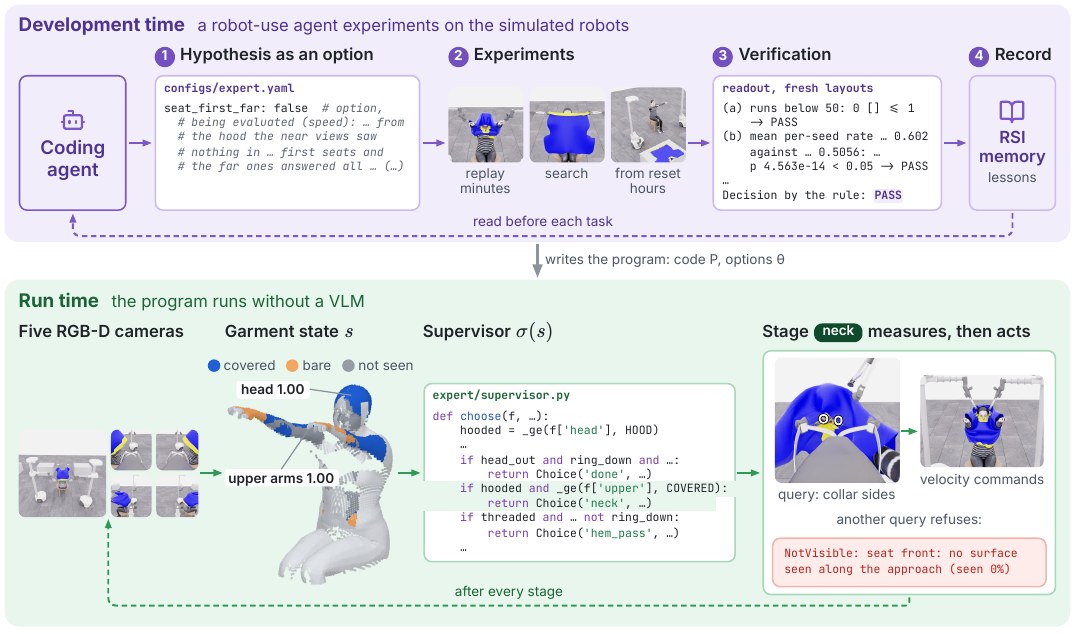}{\textwidth}
\caption{\textbf{The agent works at development time (top), and the resulting program executes without a VLM
(bottom).} Top: a hypothesis becomes an option, and verification on fresh layouts admits the configuration that contains
it, here with at most one episode below 50 points and a higher mean rate than the control (0.602 compared to 0.506
points/s). Bottom: the supervisor
$\sigma(s)$ maps the garment state (blue: covered, orange: bare, grey: not seen) to a stage, whose queries return features
(circles) or refusals (red).}
\label{fig:overview}
\end{figure*}

These systems have demonstrated tabletop~\cite{hu2026embodied,sun2026bennufork},
dexterous~\cite{ruan2026pyruadex,huang2026grimodex}, and household manipulation with one mobile
manipulator~\cite{huawei2026scaling,cherepanov2026gigaevo}, and their tabletop tasks include the folding of
garments~\cite{hu2026embodied,sun2026bennufork}. However, most of them rely on provided primitives, object models, or
learned perception models, and reported limitations include deformable~\cite{hu2026embodied} and sustained
contact~\cite{ruan2026pyruadex}. Moreover, a recent benchmark of RSI for robot-use agents leaves mobile manipulation and
deformable objects to future work~\cite{zhang2026ruaarena}, and EmbodiedSWE~\cite{shen2026embodiedswe}, which addresses
long-horizon deformable object manipulation, provides the agent with the full simulator state. Self-improvement can also
stagnate. Over 123 improvement rounds on household manipulation, the changes of an agent kept passing their tests while
the target task never succeeded, in part because the agent optimized exactly what its evaluator
measured~\cite{wang2026what}. Consequently, it remains open whether such self-improvement extends to long-horizon tasks
in which two coordinated mobile robots manipulate a garment on a body from camera observations.

Robot-assisted dressing exemplifies such a task and poses three challenges for an agent-written program.
First, a garment lacks a compact state representation and is subject to self-occlusion and occlusion by the robots, so
the program must determine which features to localize and from which viewpoints. Second, errors can propagate over the
long horizon, since a stage may complete its motion yet leave the garment in a configuration from which a subsequent
stage fails.
Third, experimental evidence is computationally expensive and potentially misleading. Simulating a single episode
requires more than an hour, whereas \emph{inexpensive evidence}, i.e., replays from saved simulator states, pilots on a
few layouts, and estimates from archived episodes, may not predict the outcome of complete episodes. For
learned policies, offline action-prediction metrics were likewise found limited in forecasting closed-loop
success~\cite{wang2026how}.

In this work, we focus on dressing a seated manikin in a T-shirt with two mobile manipulators, the task of the PhyRC
2027 challenge~\cite{dasgupta2026phyrc}. We present \method{} (\cref{fig:teaser}), a recursively self-improving
robot-use agent, named after the closed loop of hypotheses, experiments on the robots, and verification in which it
improves its program. A coding agent operates the robots at development time, designs experiments under human
supervision, and revises the program from their outcomes, so that each iteration proceeds from the program, the tools,
and the lessons of the preceding ones. Once the program completes the task, a modification is admitted only after
\emph{verification}, i.e., a test from reset on fresh layouts whose control, acceptance criteria, and analysis are
specified before the test runs. The resulting camera-only program localizes garment features through typed queries,
which return a feature or an explicit refusal, checks the effect of each stage in the observed garment state, and
manipulates the garment locally, at the regions where the body restrains it.

In the official evaluation of the challenge, our program obtained the full 50 points on every hidden layout at 0.393 points per second
and ranked first, at 2.4 times the rate of the only other team with full points. It also obtains full points
in every episode of our local evaluation, repeating a stage or the final pull on the collar in more than a third of the
recorded episodes.

Our contributions are:
\begin{itemize}
  \item We present \method{} and show that the recursive self-improvement of a robot-use agent, gated by verification and
  under human supervision, extends to long-horizon manipulation of a garment on a body with two mobile robots, yielding a
  camera-only program that ranked first in Phase~1 of PhyRC 2027.
  \item We analyze this self-improvement and show why verification is needed, since inexpensive evidence, such as replays and
  pilots on a few layouts, favoured most of the modifications that verification then rejected.
  \item We examine the findings of the agent about the task in experiments, namely typed queries with refusals and active
  looks, recovery from the observed garment state, and local manipulation where the body restrains the garment, as well as
  the robustness of the resulting program (\cref{sec:exp-robust}).
\end{itemize}
\section{Related Work}
\label{sec:related}

\subsection{Robot-Use Agents}
\label{sec:related-rua}
Isola~\cite{isola2026robotuse} introduced the term robot-use agent by analogy with computer-use
agents~\cite{anthropic2024computeruse}, and most existing work studies such agents at run time. One line of work
connects general-purpose models to the robot through a
harness~\cite{chu2026openrua,yuan2026democratizing,bagherieh2026agentic}, whereas another trains the model itself for
robot use~\cite{si2026pyruacoder,fan2026captain}. The inference latency of both has motivated speculative tool
calls~\cite{qian2026specrua} and a benchmark that couples simulation time to this latency~\cite{ruabench2026ruabench}.
SketchMate~\cite{wang2026sketchmate} instead stores a sketch of geometric primitives, which its VLM agent builds and
measures in multi-view depth, so that the VLM is called only for unfamiliar parts. However, the literature is divided on
whether the term also covers agents that operate only before execution. Cl\'eo~\cite{zhang2026cleo}, which refers to
them as \emph{robot-dev agents}, and VSAP~\cite{zhu2026vsap} distinguish them from RUAs, whereas
GrimoDex~\cite{huang2026grimodex} includes them. We adopt the broader definition, because our agent operates the robots
through their sensors and actuators. In the taxonomy of a recent survey~\cite{wang2026survey}, which organizes agentic
robotics by where a foundation model makes decisions (task orchestration, motion and action generation, or improvement)
and separates fixed-procedure from agent-directed improvement, our agent belongs to the third locus.

\subsection{Agent-Written Robot Programs}
\label{sec:related-code}
Code as Policies~\cite{liang2023code} and ProgPrompt~\cite{singh2023progprompt} generate a program for each instruction
from provided primitives, while Eureka~\cite{ma2024eureka} generates reward functions for reinforcement learning. Recent
agents instead improve themselves recursively, revising their code, skills, or instructions from execution feedback
while the weights of the VLM remain fixed~\cite{liu2026robotarsi,wen2026roborsi,zhang2026ruaarena}. However, a passed
test does not guarantee progress on the task, as the revisions of an agent for household manipulation kept passing their
tests over 123 rounds without achieving the target task~\cite{wang2026what}. When the revised artifact is a complete
program, it can be frozen and executed without a VLM, and the corresponding coding agents differ primarily in their
search procedure. COAP~\cite{hu2026embodied}, PyRUA-Dex~\cite{ruan2026pyruadex}, and BennuFork~\cite{sun2026bennufork}
accept a revision only after a test. Among them, BennuFork is most closely related to our work, since it also specifies
the acceptance criteria of a paired test on reserved layouts beforehand. However, it targets tabletop tasks, among them
the folding of garments on a table, with one program per activity, and employs three learned perception models. To
organize the search, GrimoDex~\cite{huang2026grimodex} divides it among agents with different roles, whereas
RAX~\cite{huang2026scaling} studies the influence of the exploration budget on performance. Instead of revising a single
program, RHO~\cite{elmaaroufi2026rho} and GigaEvo-Robotics~\cite{cherepanov2026gigaevo} evolve a population of
controllers and admit each candidate after a comparison with its parent on matched episodes. Others optimize or sample
the parameters of a generated structure~\cite{curtis2025trust,chen2026codeasprimitives,duan2026code}. Such systems can
be highly competitive, as HiPhys-RSI~\cite{huawei2026scaling} won the 2026 BEHAVIOR Challenge with agent-constructed
pipelines and a learned policy, and some of these programs are also executed on real
robots~\cite{ruan2026pyruadex,huang2026scaling}. In contrast, we study in simulation a single long-horizon program that
manipulates a garment on a body with two mobile robots, developed without provided primitives or learned models, and
report the outcomes of its hypotheses and experiments, including the failures.

\subsection{Robot-Assisted Dressing and Garment Manipulation}
\label{sec:related-dressing}
Most dressing systems address an individual sub-step, pulling a pre-grasped garment onto an arm, often with learned
models and haptic or force sensing~\cite{erickson2018deep,wang2023one,sun2024force}. A more complete pipeline includes
the grasp, but for a back-opening gown~\cite{zhang2022learning}. Garments that require the insertion of both arms and
the head are less studied. Clegg et al.~\cite{clegg2020learning} consider a T-shirt in simulation, pre-grasped by two
robot arms and with a cooperating human, and Joshi et al.~\cite{joshi2019framework} dress people in a sleeveless shirt
along demonstrated trajectories. Others address only the head~\cite{tamei2011reinforcement,garcia2020benchmarking} or
bimanual insertion into one opening~\cite{kotsovolis2024model}. Beyond dressing, garment perception typically
estimates the full configuration~\cite{chi2021garmentnets,xue2023garmenttracking} or task-relevant
keypoints~\cite{lips2024learning,deng2026clasp}. In contrast, we localize only the feature required by each stage and
estimate the coverage of the body. With this perception, our program completes the sequence from the pickup to both
sleeves and the head in simulation, with two mobile manipulators and cameras only.

\section{Problem Statement}
\label{sec:problem}

We consider the dressing task of Phase~1 of the PhyRC 2027 challenge~\cite{dasgupta2026phyrc}, simulated with
particle-based cloth. Two Hello Robot Stretch~4 mobile manipulators dress a seated manikin with forward-extended arms in
a short-sleeve V-neck T-shirt. Each \emph{layout} $e$ specifies which of four tables carries the shirt and a
planar rigid transformation of the manikin and its chair, of up to 10\,cm and $30^\circ$.

The public observation $o_t$ comprises five $256\times256$ RGB-D images, captured by an overview camera and by a head
and a wrist camera on each robot, and the joint positions, joint velocities, and base pose of each robot. The action
$a_t$ is a nine-dimensional velocity command for each robot. We refer to a program as \emph{camera-only} if its run-time
observations are restricted to these cameras and the proprioception of the robots. The challenge permits simulator state
only for rewards, resets, and the analysis of results.

The evaluation protocol assigns up to 50 points per episode for the pickup, both sleeves, the shoulder, both upper arms,
and the passage of the head through the neck opening with the V-neck in front. Teams are ranked by mean points, with
ties resolved by the \emph{rate}, i.e., the points excluding the pickup divided by the simulated time from the first
shirt-manikin contact to the last award.

We represent the policy as a program $\pi=(P,\theta)$ with code $P$ and options $\theta$, and formulate its development
as
\begin{equation}
  \max_{P,\,\theta}\ \E_{e\sim\mathcal{D}}\big[R(\pi;e)\big],
  \label{eq:objective}
\end{equation}
where $\mathcal{D}$ denotes the distribution of layouts and $R$ the evaluation criterion of the challenge, i.e., the
points and, among programs with equal points, the rate. We require the program to compute an action at every control
step, at 20\,Hz, without calls to a VLM. The simulator waits for each action, but the computation time contributes to the
budget of 900\,s per episode. Since the scorer computes $R$ from simulator state, the program cannot observe its own
score.
\section{Method}
\label{sec:method}
We first describe the robot-use agent and its interface to the robots (\cref{sec:agent}), its recursive
self-improvement (\cref{sec:loop}), and the verification of its modifications (\cref{sec:verification}), as illustrated
in \cref{fig:overview}. We then present the typed queries through which the agent develops perception
(\cref{sec:perception}) and summarize the resulting program (\cref{sec:program}).

\subsection{A Robot-Use Agent at Development Time}
\label{sec:agent}
We employ a general-purpose coding agent, Claude Code~\cite{anthropic2025claudecode} with Claude Opus~5.5, with access
to a shell, files, and sub-agents, but without any robot-specific tool. The agent operates the robots by executing
episodes in the simulator through the shell, inspecting the logs, the scores, and the rendered camera images, and
editing the program between episodes. The challenge provides the simulation environment and the public scorer, but no
perception or control primitives. Consequently, the agent develops the code $P$ and the options $\theta$ in
\cref{eq:objective} on the raw interface, without demonstrations or pretrained models. It accesses simulator state only
for the purposes permitted by the challenge, i.e., rewards, resets, and the analysis of results.

Besides the program, the agent develops the tools for its own experiments. These include a recorder of episodes, the
three kinds of experiment described in \cref{sec:loop}, ground-truth implementations of the perception queries
(\cref{sec:perception}), and analysis scripts. It also maintains a memory of design decisions and lessons, the
RSI memory, which persists across its sessions.

\subsection{Recursive Self-Improvement}
\label{sec:loop}
\textit{Improvement loop.} At iteration $k$, the agent holds the program $\pi_k$, its tools $\mathcal{T}_k$, and its
memory $\mathcal{M}_k$. It reads the memory, formulates a hypothesis, implements this hypothesis as a modification
$m_k$, i.e., an option that is disabled by default, and gathers evidence with its tools. Once the program completes the
task, it changes only through verification $V$ (\cref{sec:verification}),
\begin{equation}
  \pi_{k+1}=
  \begin{cases}
    \pi_k\oplus m_k & \text{if } V(\pi_k\oplus m_k,\,\pi_k;\,\mathcal{E}_k)=1,\\
    \pi_k & \text{otherwise},
  \end{cases}
  \label{eq:rsi}
\end{equation}
where $\pi_k\oplus m_k$ denotes the program with the option enabled, $\pi_k$ serves as the control, and $\mathcal{E}_k$
is a set of fresh layouts. In both cases, the report of the experiment and its lessons enter the memory, yielding
$\mathcal{M}_{k+1}$, and new instruments extend the tools to $\mathcal{T}_{k+1}$. The process is recursive in the sense
that each iteration proceeds from the program, the tools, and the lessons of the preceding ones, while the weights of
the VLM remain fixed.

\textit{Experiments.} Since complete episodes are computationally expensive, the agent designs experiments at three
levels of cost. A \emph{replay} evaluates a late stage within minutes from a simulator state saved at a stage boundary,
from which a \emph{parameter search} can also optimize the continuous parameters of the stage using the cross-entropy
method~\cite{rubinstein1999cross}. Finally, a \emph{test from reset} evaluates complete episodes on fresh layouts. The
agent first constructs a program that completes the task, using replays, parameter searches, and small tests from reset.
Verification applies once this program completes the task on most layouts, because evidence from saved states may not
generalize to complete episodes (\cref{sec:exp-process}).

\textit{RSI memory.} The context of the agent is limited, so its knowledge persists in files that it reads before each
task and rewrites afterwards, namely a status document, a record of design decisions, and a file of lessons. Each lesson
states in a single sentence what succeeded or failed in which setting and refers to the report of the experiment that
demonstrates it.

\textit{Parallel search and human input.} After a single agent has developed the program, we execute the same loop with
a team of Claude and Codex~\cite{openai2025codex} agents, the \emph{parallel search}, to increase its rate. Researcher
agents formulate hypotheses, critic agents review them, and a lead agent selects those to be tested. Each hypothesis
specifies a prediction with a success and a kill criterion before its experiment. Candidates that pass inexpensive
screens on replays or a few layouts are combined and submitted to verification against the configuration without the
modifications of the search. The submitted configuration is the last candidate that passed. A human supervisor specifies
the goals, resolves questions about the rules, allocates computational resources, and contributes design ideas. Two
principles of the program, local manipulation and stage selection from the observed garment state, originate from the
human supervisor.

\subsection{Verification}
\label{sec:verification}
Since the agent evaluates its own modifications, and inexpensive evidence from saved states or a few layouts may not
predict the outcome of complete episodes (\cref{sec:exp-process}), we require an explicit acceptance protocol. We define
\emph{verification} as a test from reset on fresh layouts, for which the agent specifies the layouts, the control, the
acceptance criteria, and the analysis before the test runs. The layouts were not used in any previous experiment, and
the agent does not read partial results. For example, a candidate of the parallel search passes verification if at most
one episode remains below 50 points, its mean rate exceeds that of the control at $p<0.05$, and neither repeated neck
stages nor slow episodes increase. A modification that passes becomes the default. In contrast, one that fails remains
disabled or is removed, and its report is preserved, so that a later iteration does not repeat it.

\begin{figure*}[t]
\centering
\figfile{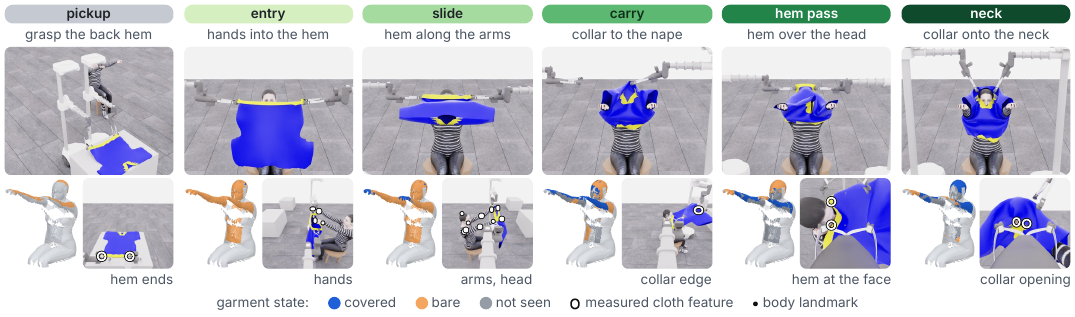}{\textwidth}
\caption{\textbf{The six stages in one episode.} Each stage starts from the observed garment state, and a stage that
grasps cloth first localizes its grasp feature. Top: the scene. Bottom left: the initial garment state (blue: covered,
orange: bare, grey: not seen). Bottom right: the first measurement in the camera image, with cloth features (circles)
and body landmarks (dots).}
\label{fig:stages}
\end{figure*}

\subsection{Perception as Typed Queries}
\label{sec:perception}
The agent develops the strategy of the program against an interface of typed queries, each of which requests one
geometric feature. During development, a ground-truth implementation answers these queries from simulator state, which
separates strategy errors from perception errors. Camera-based implementations then replace it query by query, and the
agent compares each of them with the ground-truth answer on the same frames. The submitted program contains only the
camera-based implementations.

\textit{Body registration.} The manikin and its chair undergo a single planar rigid transformation, so three degrees of
freedom determine all body landmarks. The program registers a depth template of both to the depth observations using a
coarse search followed by robust point-to-plane ICP~\cite{chen1992object}. We construct this template once from camera
views of the nominal layout.

\textit{Typed queries.} In contrast to the manikin, the garment is deformable, and a single rigid registration cannot
estimate its configuration. We instead localize only the feature required by the current stage, such as the hem across
the face or the edge of the collar, a task-specific geometric abstraction comparable to the sketches of
SketchMate~\cite{wang2026sketchmate}. We formalize this localization as a typed query $q$, which maps the observation
$o$ and a search window $W$, determined from the body landmarks, to \begin{equation}
q(o,W)\in\mathcal{X}\cup\mathcal{N},   \label{eq:query} \end{equation} where $\mathcal{X}$ denotes the set of possible
features, i.e., 3-D points or small point sets, and $\mathcal{N}$ a set of four \emph{typed refusals}. The query
segments the RGB-D images into cloth, body, robot, and background and localizes the feature within the window. It
returns a refusal if no camera observes the window (\emph{not visible}), if the feature is absent from the visible
window (\emph{not found}), if the cloth violates a precondition of the query (\emph{state mismatch}), or if the
measurement is known to be unreliable (\emph{not validated}).

\textit{Active looks.} During grasping, the robots often occlude the feature, and distant cameras provide limited
spatial resolution. We address these limitations through active perception. Before grasp execution, the gripper moves to
a pre-grasp pose predicted from the landmarks, where its camera localizes the target at close range. If this query is
refused, a robot with an empty gripper repositions its wrist or head camera to an alternative viewpoint.

\textit{Garment state.} The supervisor requires a global description of the garment, which we represent by the coverage
of body regions on the arms, head, neck, and torso. For a region $r$ with $n_r$ template points,
of which $n_r^{\mathrm{c}}$ are observed as covered by cloth and $n_r^{\mathrm{b}}$ as bare, we define the covered and
the seen fraction as
\begin{equation}
  c_r=\frac{n_r^{\mathrm{c}}}{n_r^{\mathrm{c}}+n_r^{\mathrm{b}}},\qquad
  v_r=\frac{n_r^{\mathrm{c}}+n_r^{\mathrm{b}}}{n_r},
  \label{eq:covered}
\end{equation}
and consider regions with a low seen fraction as unknown. We define the garment state as
\begin{equation}
  s=\big(\{c_r,v_r\}_r,\,h_1,h_2,\,d,\,\tau\big),
  \label{eq:state}
\end{equation}
where $h_j$ indicates whether gripper $j$ holds cloth, i.e., is closed with cloth observed at its fingertips, $d$
denotes the distance between the two grips, and $\tau$ indicates whether cloth is located on a table or the floor.

\subsection{The Resulting Program}
\label{sec:program}

\textit{Stages.} As shown in \cref{fig:stages}, the program comprises six stages, whose order follows from the
dimensions of the garment (\cref{sec:exp-strategy}). In the \emph{pickup}, both robots grasp the hem of the back
\emph{panel} (the shirt has a front and a back panel) and transport the shirt to the manikin. The \emph{entry} inserts
the hands into the open hem, and the \emph{slide} draws the hem along the arms until both arms are inside the shirt and
the back hem lies across the face. During the \emph{carry}, one robot transports the back half of the collar from the
hands over the crown to the nape, threading both arms into the sleeves, and the other secures a sleeve on the arm. The
\emph{hem pass} then transports the back hem from the face over the crown and down the back. The back panel then covers
the head in a hood-like configuration, with the collar in front of the face. In the \emph{neck} stage, the robots
\emph{seat} the collar (pull it down onto the neck) at the nape and below the chin, push the sleeves toward the
shoulders, transport the collar over the crown onto the neck, and seat it again.

\textit{Supervisor.} Since a stage can complete its motion without achieving its intended effect, the supervisor
estimates the garment state $s$ initially and after each stage. The program proceeds to the successor of a completed
stage only if the state satisfies the postcondition of this stage, e.g., covered upper arms after the carry. Otherwise,
and after a stage terminated by an unsuccessful grasp or a refused query, a decision list $\sigma(s)$ selects the stage
from the state alone, which can be an earlier stage whose effect was lost or a later one. At the end of the task,
however, the camera observations are insufficient to determine the collar height required by the scorer. While the state
indicates a dressed manikin, the program repeats the final seating of the collar up to four times (each a
\emph{reseat}) and then the neck stage.

\textit{Motion and implementation.} All arm motions are executed by one synchronized primitive, in which both robots
follow a shared phase, so that neither gripper advances while the garment restrains the other. The program senses no
forces, and a motion terminates when the tracking error no longer decreases, which is its only indication of resistance
by the garment.

\section{Experiments}
\label{sec:experiments}

\subsection{Setup}
\label{sec:setup}
We evaluate the submitted program in the simulation environment of the challenge (Isaac Sim 6.0.1) with a shirt-manikin
friction coefficient of 0.5, the value of the final evaluation. All layouts are randomized and were not used in any
previous experiment. On the layouts of the verification that admitted the submitted configuration, a recorder logs the
events, perception queries, and scorer diagnostics. On further layouts, which were not involved in this selection, we
execute the submitted archive with the official evaluator. The recorder terminates an episode when all 50 points are
awarded, whereas the official evaluator continues until the time limit. We report the points, the proportion of episodes
with full points, and the rate (\cref{sec:problem}).

For the ablation studies, we modify a single element of the environment or of the program and evaluate all conditions on
the same held-out layouts. These episodes end after 400\,s of simulation plus computation time or 150 simulated seconds
without an award, which would have cut off the last award in fewer than 2\% of the local episodes of the submitted
program. We report shares and paired rates and, given the small number of layouts per condition, interpret only large
effects.

\subsection{Does the Program Solve the Task?}
\label{sec:exp-result}
\begin{table}[t]
\centering
\caption{Top five teams on the final leaderboard of PhyRC 2027 Phase~1~\cite{dasgupta2026phyrc}. Points
(of 50) are the mean over the same three hidden layouts, Dressed counts the layouts on which the manikin was fully
dressed, and the rate in points per second only breaks ties.}
\label{tab:leaderboard}
\footnotesize
\setlength{\tabcolsep}{4pt}
\begin{tabular}{@{}clccc@{}}
\toprule
Rank & Team & Points & Dressed & Points/s \\
\midrule
1 & \textbf{Ours} & \textbf{50.00} & \textbf{3 of 3} & 0.393 \\
2 & eminmeydanoglu (ITU Aksoy Lab) & \textbf{50.00} & \textbf{3 of 3} & 0.163 \\
3 & xtli312 (Style3D) & 35.00 & 2 of 3 & 0.163 \\
4 & Raj Patil & 35.00 & 2 of 3 & 0.091 \\
5 & cmu\_rchi & 28.33 & 1 of 3 & 0.516 \\
\bottomrule
\end{tabular}
\end{table}

\Cref{tab:leaderboard} presents the top five teams on the final leaderboard of the
challenge~\cite{dasgupta2026phyrc}. Our program ranked first, achieving the maximum of 50 points on each of the three
hidden layouts at a rate of 0.393 points per second. Only one other team achieved full points on all three layouts, at
0.163 points per second. The following two teams dressed the manikin on two of the three layouts, and most teams obtained
at most the five points of the pickup, which suggests that reliable dressing remains challenging.

Our local evaluation shows the same reliability, with full points in every episode. With the official evaluator, which
continues until the time limit, the local episodes end a median of 586\,s after the last award, all with both upper arms
still enclosed by the sleeves. The rate is $0.60\pm0.10$ points per
second (mean and standard deviation) with the recorder and $0.58\pm0.12$ with the official evaluator, and the median
time between the first contact and the last award is 71\,s. The computational requirements are also low, with a median
of 4.9\,ms and an average of 10.6\,ms per control step on a CPU.

However, the rate on the hidden layouts is lower than both local means, and we cannot determine the cause without access
to these episodes. Sampling variability is an unlikely cause, since only 6\% of the local rates are 0.393 or less, and
three random ones average this or less with about 1\% probability.

\subsection{How Robust Is the Policy?}
\label{sec:exp-robust}
We change one property of the environment at a time under the protocol of the ablation studies, with its shorter limits,
while the program and its options remain as submitted. Since the simulator is not deterministic, we first repeat the
unmodified program, and two runs obtain full points in 94\% of their episodes. Where full points are missed, the neck
stage repeats until the time limit and the episode ends with 30 points, although the other run obtains full points on
the same layout. Without friction between shirt and manikin, the program obtains full points on 88\% of the layouts,
which is within this variation. Its full-point episodes are faster (0.94 compared to 0.60 points per second), likely
because a motion advances only while the grippers track their targets, and a sliding garment resists less.

In contrast, the program is sensitive to the garment size. With the shirt scaled by $-5\%$ and $+5\%$, it obtains
full points on only 38\% and 63\% of the layouts, and every episode repeats at least one stage. The episodes that
fail remain at the points of the pickup or stop after the slide, likely because the paths of the entry and the slide
are constants set for the shirt of the challenge. Thus, the program is robust to the layout randomization and to the
removal of friction, but the agent would have to adapt it to another garment size in further iterations.

\subsection{What Does Verification Contribute to the Self-Improvement?}
\label{sec:exp-process}

Verification rejected seven of the 15 modifications submitted to it (11 by the single agent, four by the parallel
search), although each had been considered sufficiently promising.

The parallel search rejected most hypotheses before verification, typically with a screen on replays or a few layouts. Only candidates that pass their screens proceed to verification
(\cref{sec:verification}), and three of four such verifications passed. The last one
admitted the submitted configuration, with a mean rate of 0.602 points per second compared to 0.506 without the
modifications of the search ($p<10^{-13}$, \cref{fig:teaser,fig:overview}).

Interestingly, this configuration combines two ideas that had each been rejected individually. One of them, a shortened
trajectory of the hem pass, failed its own verification, where it increased the share of episodes with a repeated neck
stage from 10\% to 25\%. The submitted configuration applies it only in episodes without the risk sign, a slow pull
during the carry (\cref{sec:exp-supervisor}). Consequently, a refutation applies to the tested configuration and not
necessarily to the underlying idea.

Inexpensive evidence can also be misleading. Five of the seven modifications that failed verification had been favoured
by replays, a pilot on a few layouts, or an estimate from archived episodes. Two of these five would have
degraded the program, namely the shortened hem pass and one that
reduced the mean rate by 4\%. The initial explanations of the agent require similar caution, since in 13 recorded cases
its first explanation of a failure was replaced after a targeted measurement. These findings are
consistent with a recent survey~\cite{li2026when}, which observes that program generation is becoming inexpensive while
trustworthy evidence remains costly.

The agent also implemented and tested design ideas of the human supervisor. Two of them became the principles of
\cref{sec:loop}, whereas a third, an auxiliary pull on the back hem during the carry, proved ineffective at the evaluation
friction.

\subsection{How Does the Garment Constrain the Strategy?}
\label{sec:exp-strategy}
The remaining subsections examine the findings of the agent about the task itself, beginning with the strategy. The
order of the stages follows from the dimensions of the garment. With both arms
inserted, the hem must pass a loop of 1.2--1.3\,m around the head and both arm roots, which requires a circumferential
strain of 8--17\% relative to its rest length of 1.11\,m. Nevertheless, the insertion of both hands must precede that of
the head, since a subsequent insertion of the second hand would require a loop of 1.3--1.4\,m. The collar circumference
is similarly smaller than that of the head, and a vertical trajectory from above requires a strain of about 18\%, less
than a frontal trajectory over the face.

A more direct strategy would pull the shirt on by its hem alone. The slide attempts this pull, since its planned path
continues over the head and down the back, but in every recorded episode the pull ends far from its commanded end point.
When the slide releases the hem, the farther gripper remains a median of 30\,cm (at least 25\,cm) from this point.
Consequently, the program manipulates the garment locally, where the body restrains it, i.e., the collar at the head, the
sleeves at the hands and upper arms, and the hem across the face. Many individual motions also terminate early. A
median of 12 motion segments per recorded episode terminate before their geometric end, 86\% of them because
the tracking error stops decreasing, which the program interprets as resistance of the garment.

\subsection{How Often Is Recovery Needed?}
\label{sec:exp-supervisor}
We analyze the recorded episodes to determine how frequently recovery is necessary. A
single execution of the six stages achieved full points in 63\% of the recorded episodes. In 29\%, it yielded only
30 or 40 points, and one to four reseats earned the remaining points. In the remaining 8\%, the supervisor
repeated a stage, mostly only the neck stage, and the hem pass or the carry in 2\% of all episodes. The average rate
decreases accordingly, from 0.65 points per second for a single pass to 0.58 with reseats and 0.32 with repeated stages.

Assuming identical motions up to the first recovery, these records also bound simpler programs. Reseats, which use no
information from the garment state, would raise the proportion of full points from 63\% to at most 92\%, and neck
repetitions to 98\%, whereas the state-based selection of a stage before the neck is necessary in only 2\% of the
episodes. Thus, more than a third of the episodes require recovery, predominantly through repetition at the end of the
task.

In contrast, typed refusals occur in every recorded episode (two in the median). More than half report no front edge of
the collar below the face, which the program interprets as passage of the chin. In 4\% of the episodes, a refusal
terminates a stage.

An observation during the carry also indicates which episodes are likely to repeat a stage. The pull that threads the
arms into the sleeves advances only while the gripper tracks its target, so its duration increases with cloth
resistance. After a pull of 4\,s or more (2.5\,s in the median), which we refer to as the \emph{risk sign}, the program
executes the hem pass and the neck stage with conservative parameters, and otherwise with parameters for faster
execution. The risk sign, whose threshold was fixed beforehand, occurs in 7\% of the recorded episodes. Two thirds of
these later repeated a stage, compared to 3\% of the others (Fisher's exact test, $p<0.001$). This association is
confounded, because the program responds to the sign with conservative parameters, which may cause some repetitions.
Nevertheless, the pull duration identifies episodes with a likely repetition about a minute in advance.

\subsection{Is Task-Specific Perception Needed?}
\label{sec:exp-perception}
\begin{table}[t]
\centering
\caption{Offline comparison of our perception with general-purpose alternatives. Body: mean error at the hand tips (mm)
and CPU time per call (s). Cloth: targets found (of 32), mean error on the targets answered by our queries (cm), targets
at which the gripper would attach the intended panel, and refusals in the two moments without a target.}
\label{tab:perception}
\footnotesize
\setlength{\tabcolsep}{3.2pt}
\begin{tabular}{@{}l cc cccc@{}}
\toprule
 & \multicolumn{2}{c}{Body} & \multicolumn{4}{c}{Cloth} \\
\cmidrule(lr){2-3}\cmidrule(l){4-7}
Method & Error & CPU & Found & Error & Panel & Refused \\
\midrule
Ours & \textbf{3.1} & \textbf{0.49} & 27 & \textbf{0.6} & 27 & \textbf{2} \\
\quad without active looks & -- & -- & 2 & 0.7 & 2 & 2 \\
FPFH + RANSAC + ICP & \textbf{3.1} & 0.79 & -- & -- & -- & -- \\
Landmark prior + offset & -- & -- & 32 & 2.2 & 31 & 0 \\
DINOv3 features, lifted & 13.7 & 12.5 & 32 & 9.2 & 13 & 0 \\
\quad + refinement / cloth mask & 4.7 & 4.9 & 32 & 1.5 & 29 & 0 \\
VLM pointing, lifted & 17.2 & -- & 32 & 12.7 & 23 & 0 \\
\quad + cloth snap & -- & -- & 32 & 5.6 & 24 & 0 \\
\midrule
Exact pixel, lifted & 9.1 & -- & 28 & 8.7 & 18 & -- \\
\quad + cloth snap & -- & -- & 28 & 2.8 & 18 & -- \\
\bottomrule
\end{tabular}
\end{table}

\begin{figure}[t]
\centering
\figfile{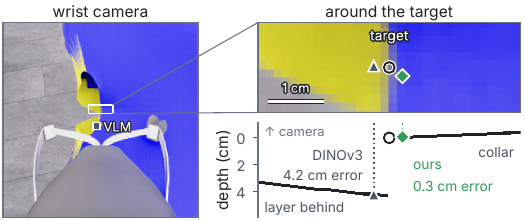}{\columnwidth}
\caption{\textbf{Lifting a pixel at a cloth edge can yield the layer behind it.} Left: wrist camera image before the
collar pinch. Right: target region and depth profile. DINOv3 selects a point two pixels from the target but errs by
4.2\,cm (0.2\,cm with cloth mask and nearest depth), our query by 0.3\,cm, and the VLM by 23 pixels.}
\label{fig:perception}
\end{figure}

We compare our perception offline with general-purpose alternatives on recorded observations, with simulator state as
ground truth. For the body, we align our template using a standard registration based on FPFH
features~\cite{rusu2009fast}, RANSAC~\cite{fischler1981random}, and ICP. We also evaluate methods that lift a selected
pixel to 3-D using the measured depth, based on either frozen DINOv3 features~\cite{simeoni2026dinov3} matched to
annotated examples from other layouts or, similar to MOKA~\cite{fang2024moka}, a VLM, GPT-6.2.
As references, we lift the ground-truth pixel of each target and predict cloth targets from the body landmarks with a
constant offset fitted on other episodes (landmark prior). The evaluation comprises held-out layouts for the body and
recorded moments for the cloth, at the pre-grasp poses of the collar pinch and the hem pinch, where a \emph{pinch}
grasps a cloth edge between the fingers. These moments contain 32 cloth targets, and two of the moments contain no
target, because the hem does not cross the face. We exclude the moments on which the thresholds of our queries were set
and report the variant of each baseline with the lowest error on these data.

As shown in \cref{tab:perception}, the standard registration achieves the same accuracy as ours at the hand tips
(3.1\,mm). Thus, a general-purpose algorithm suffices for registration, and the task-specific component is the template
with its landmarks. In contrast, the accuracy of the pixel-based methods is substantially limited by the lifting. Even
the ground-truth pixel of a hand tip yields an error of 9.1\,mm, because its depth describes the visible surface,
whereas the landmark is a point of the body model. On the cloth, this error increases to 8.7\,cm, because the targets
are located on edges, where the depth often corresponds to the surface behind them (\cref{fig:perception}).

The typed queries achieve the lowest cloth error on the targets that they answer (0.6\,cm) and are the only method that
refuses in the moments without a target. They also refuse five existing targets, and without active looks, they localize
only two of the 32. In closed loop, the program without active looks obtains only the five points of the pickup in every
episode, because the collar query of the carry refuses in every attempt. However, two general alternatives predominantly
attach the intended panel. Restricted to the cloth mask and lifted with the nearest depth in a small window, the DINOv3
match achieves an error of 1.5\,cm and attaches the intended panel at 29 targets. The landmark prior achieves 2.2\,cm
and 31 targets, compared to the 27 that our queries answer. In contrast, lifting a selected pixel at its own depth
yields errors of 9 to 13\,cm. On these data, the queries thus contribute refusals and sub-centimetre accuracy, whereas
general alternatives can also grasp the intended panel.

As the landmark prior requires predictable targets, we compute the distance of each recorded target to the best constant
point in the body frame. It averages about 1\,cm for the pinches of the carry and hem pass, of which 2 to 6\% exceed
3\,cm, and about 5\,cm for the first seat of the collar, where 87\% exceed 3\,cm, then about 2\,cm for the sleeves and 1
to 2\,cm for the final seat. Thus, the garment configuration is reproducible up to the hem pass and most
uncertain when the neck stage begins.

\subsection{Limitations}
\label{sec:limitations}
Our study has several limitations. All results are obtained in
simulation, where the grasp model attaches cloth vertices to a closed gripper, whereas a physical grasp can slip. The
score does not measure the forces exerted on the body, so the results do not address human safety. The program senses no
forces and detects cloth resistance only through the tracking error. Since awards are retained and the camera
observations are insufficient to determine the collar height, we confirm the final state only for the upper arms. The
strategy, the body template, and the landmarks are specific to one garment and one seated body. A different task would require further development, which relies on simulator
state and incurs its computational cost again.

\section{Conclusion}
\label{sec:conclusion}
We presented \method{}, a robot-use agent that recursively improves a program at development time, under human
supervision and gated by verification, and delivers a program that executes without a VLM. The program dresses a seated
manikin with two mobile manipulators from camera observations. It won Phase~1 of the PhyRC 2027 challenge with the full
50 points on every hidden layout at 0.393 points per second, and it achieves full points in every episode of our local
evaluation.
During the self-improvement, inexpensive evidence from replays, pilots on a few layouts, and archived episodes favoured
most of the modifications that verification subsequently rejected, which shows that such evidence cannot replace
verification from reset on fresh layouts. Two directions remain open: adapting the program to other garments, since it
is sensitive to the garment size, and transferring it to physical robots, where a grasp can slip and the forces on the
body must be measured.

\bibliographystyle{abbrvnat-short}
\bibliography{references}

\end{document}